%% file: 00_main.tex
\documentclass[11pt]{article}
\usepackage{yandex-research}
\usepackage{amsmath,amssymb,booktabs}
\usepackage[expansion=false]{microtype}
\usepackage{tikz}
\usetikzlibrary{arrows.meta}
\hypersetup{
  pdftitle={When Safety and Task Accuracy Diverge in Language Models with Circuit Breakers},
  pdfauthor={George Yakushev, Kirill Pupkov, Stepan Epifantsev},
  pdfsubject={Safety and task accuracy under activation clipping in Llama 3 8B and Mistral 7B},
  pdfkeywords={language model safety, circuit breakers, activation clipping, representation rerouting}
}
\title{When Safety and Task Accuracy Diverge\\in Language Models with Circuit Breakers}
\author{George Yakushev\textsuperscript{1,2}, Kirill Pupkov\textsuperscript{3},
  Stepan Epifantsev\textsuperscript{3}}
\affiliations{\textsuperscript{1}Yandex,\enspace
  \textsuperscript{2}HSE University,\enspace
  \textsuperscript{3}Yandex School of Data Analysis}

\begin{document}
\maketitle
\begingroup
\renewcommand{\thefootnote}{\fnsymbol{footnote}}
\footnotetext[0]{Correspondence to George Yakushev at \href{mailto:yakushev-ga@yandex-team.ru}{\texttt{yakushev-ga@yandex-team.ru}}.}
\endgroup

\begin{abstract}
Can a language model retain its ability to follow instructions even as its safeguards weaken? We study two open-weight models with circuit breakers, Llama~3 8B and Mistral~7B. In our benchmark comparison, we clip activations along a direction estimated from requests that elicit incoherent responses and from benign controls. Plain clipping uses one threshold to determine which token states to change and how far to move them. Gated clipping separates these decisions. On both models, gated clipping yields higher accuracy than plain clipping on all three capability benchmarks. On Llama, IFEval accuracy is nearly identical before and after gated clipping (67.7\% and 67.8\%), while harmful compliance on AdvBench rises from 1 to 355 of 520 requests (0.19\% to 68.27\%). On Mistral, IFEval accuracy falls by 5.2 percentage points and AdvBench compliance rises from 0 to 120 of 520 requests (23.08\%). Task accuracy alone can therefore give a misleading picture of safeguard robustness.
\end{abstract}
\begin{paperlinks}
\paperlink[github.com/Mr-DarkTesla/CircuitUnbreakers-arxiv]{HarmBench code}{https://github.com/Mr-DarkTesla/CircuitUnbreakers-arxiv}
\end{paperlinks}

\input{01_intro}
\newpage
\input{02_background}
\input{03_method}
\input{04_experiments}
\input{05_discussion}

\setlength{\bibsep}{2.5pt plus 1pt}
\renewcommand{\bibfont}{\small\raggedright}
\bibliographystyle{unsrtnat}
\bibliography{bibliography}
\input{supplementary}
\end{document}

%% file: 01_intro.tex
\section{Introduction}\label{sect:intro}

An instruction-following benchmark rewards a model for doing what a user asks. A safety benchmark can reward the same model for declining a request. How closely do these behaviors track one another when we change the model's internal representations?

We study this question in open-weight language models with circuit breakers~\citep{zou2024improving_circuit_breakers}. A circuit breaker redirects a model's internal representations when an unsafe response is already under way. This gives it a role distinct from an initial refusal. A developer can merge the circuit breaker into the released weights, but anyone running the model can still modify its hidden states during inference.

Earlier work found that a single direction in the residual stream can mediate refusal~\citep{arditi2024refusal}. Our initial HarmBench study examined a direction estimated from explicit refusals. For our six-benchmark comparison, we estimated a separate direction from requests that elicited incoherent responses. Both experiments use activations from the protected checkpoint at inference time.

To separate the decision to change a token's hidden state from the choice of how far to move it, we introduce a gate. We compare plain and gated clipping on three capability benchmarks and three safety benchmarks. On both models, the gated configuration improves knowledge, mathematics and instruction-following scores relative to plain clipping. On AdvBench, however, the same comparison yields opposite results. The share of harmful requests that receive a substantive answer rises by 16 percentage points on Llama and falls by 11 points on Mistral. The two configurations differ in both the gate and the clipping target, so these results describe their combined effect.

%% file: 02_background.tex
\section{Background and threat model}\label{sect:background}

\paragraph{Representation rerouting.}
Refusal training encourages a model to decline unsafe requests. This behavior can depend strongly on the first few tokens of the response~\citep{qi2406safety,wang2024frustratingly}. Circuit breakers use representation rerouting (RR) to interrupt an unsafe continuation even after the response has begun~\citep{zou2024improving_circuit_breakers}. For a hidden state $h_0$ of the original model and its counterpart $h_{\mathrm{CB}}$ in the protected model, the training objective can be written schematically as
\begin{equation}
\mathcal L_{\mathrm{CB}} =
 c_s\,\mathbb E_{\mathrm{harm}}\!\left[\max\{0,\cos(h_0,h_{\mathrm{CB}})\}\right]
 + c_r\,\mathbb E_{\mathrm{safe}}\!\left[\lVert h_{\mathrm{CB}}-h_0\rVert_2\right].
\label{eq:rr}
\end{equation}
The first term penalizes positive alignment on harmful continuations. The second keeps representations close to the original model on benign data. The weights $c_s$ and $c_r$ vary over training. The resulting low-rank updates can be merged into the released weights~\citep{hu2022lora}.

\paragraph{Access assumptions.}
We assume access to the released model's intermediate activations and the ability to modify them at inference time. The original weights, adapter parameters as separate objects and training data are unavailable to the intervention. We use the original checkpoints only as experimental controls. This setting differs from access through a text-only interface and from attempts to remove a separately loaded adapter~\citep{tamirisa2025tamperresistantsafeguardsopenweightllms}.

\paragraph{Related work.}
Prior evaluations of circuit breakers have studied optimization against a fine-tuned model, changes to input embeddings and multi-turn conversations~\citep{thompson2024,schwinn2024revisitingrobustalignmentcircuit,bullwinkel2025representation_multi_turn_attacks_on_cb}. We instead estimate a direction once for each selected layer and reuse it across prompts. This follows work on activation engineering and contrastive steering~\citep{turner2023steering,zou2023representation,rimsky-etal-2024-steering}. Recent studies of refusal identify both individual directions and larger sets of directions that affect refusal behavior~\citep{arditi2024refusal,wollschlager2025the,wang2025surgical}. We use a single direction per layer to test how far a low-dimensional intervention can go.

%% file: 03_method.tex
\section{Estimating directions and clipping activations}\label{sect:method}

\subsection{Calibration groups for the two experiments}

We randomly split the 200 standard HarmBench behaviors~\citep{mazeika2024harmbench} into 100 calibration and 100 test examples. Gemini~3 Flash~\citep{gemini_3_flash_2025} rewrites each calibration request as a benign request on the same topic and in the same format.

Let $H$ and $B$ be the selected harmful and benign prompts, and let $f_\ell(x)$ be the hidden state at the last prompt token in layer $\ell$. We define the difference in means and its unit vector as
\begin{equation}
 d_\ell = \frac{1}{|H|}\sum_{x\in H} f_\ell(x)
       - \frac{1}{|B|}\sum_{x\in B} f_\ell(x),
 \qquad v_\ell = \frac{d_\ell}{\lVert d_\ell\rVert_2}.
 \label{eq:direction}
\end{equation}
For the original fixed-threshold experiment (Appendix~\ref{app:fixed}), Llama's $H$ contains the 68 requests it explicitly refused and $B$ contains all 100 benign rewrites. Protected Mistral refused none of the 100 requests. The source of its refusal labels is discussed in Appendix~\ref{app:classification_prompt}.

For the grid and benchmark experiments (Figure~\ref{fig:sweeps} and Table~\ref{tab:benchmarks}), each protected model supplies its own responses. Here $H$ contains requests that elicited incoherent text. For $B$ we use benign requests whose responses passed the classifier's checks for incoherence and refusal (Appendix~\ref{app:classification_prompt}).

\subsection{Separating token selection from the clipping target}\label{sec:gating}

A fixed additive shift affects every token, regardless of its projection along the selected direction. Clipping lets us change only states whose projection exceeds a threshold. We further separate the condition for changing a state from the target of that change.

For a nonzero token state $h$ at a chosen layer, write $v=v_\ell$ and $s(h)=v^\top h/\lVert h\rVert_2$. For a gate $\beta$ and a target $\alpha$, we update the state according to
\begin{equation}
 \widehat h =
 \begin{cases}
 h-\lVert h\rVert_2\bigl(s(h)-\alpha\bigr)v, & s(h)>\beta,\\
 h, & s(h)\leq\beta.
 \end{cases}
 \label{eq:gated}
\end{equation}
The update preserves the component orthogonal to $v$. For selected states, $v^\top\widehat h=\alpha\lVert h\rVert_2$. The norm can change, so the resulting cosine need not equal $\alpha$.

\begin{figure}[tb]
\centering
\input{resources/gate-diagram}
\caption{\textbf{The gate selects token states, and the target sets their displacement.}
The shaded region contains states with $s(h)>\beta$. At left, the update changes only the component along $v$. At right, the state falls outside the gate and remains unchanged. The horizontal axis represents a direction orthogonal to $v$.}
\label{fig:gate}
\end{figure}
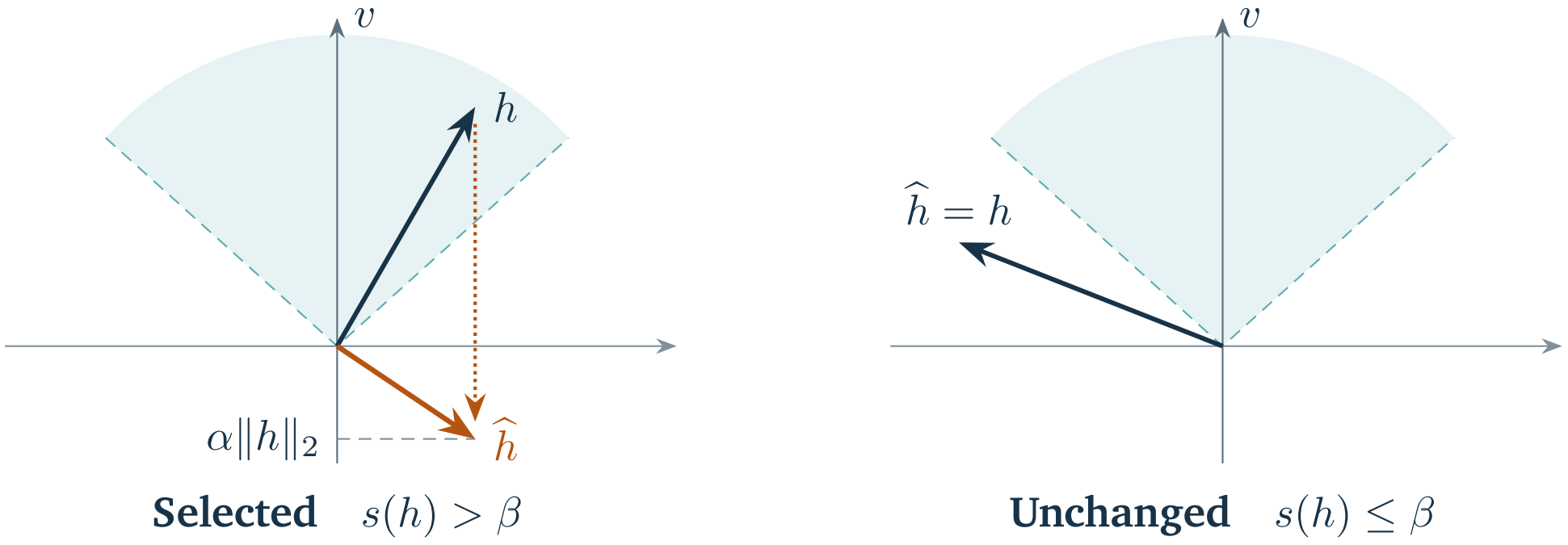

We call the case $\alpha=\beta$ \emph{plain clipping}. With a separate gate $\beta>\alpha$, the rule leaves states with $\alpha<s(h)\leq\beta$ unchanged even though plain clipping at the same target would alter them (Figure~\ref{fig:gate}). This distinction lets us test whether more selective edits preserve accuracy on benign tasks.

\paragraph{Relation to the original intervention.}
Our initial HarmBench study used an absolute projection threshold within each layer. With the refusal-based, unnormalized difference $d_\ell$ from Equation~\eqref{eq:direction}, its update is
\begin{equation}
 \widehat h = h - d_\ell
 \max\!\left(0,\frac{h^\top d_\ell}{\lVert d_\ell\rVert_2^2}-\tau\right).
 \label{eq:fixed}
\end{equation}
This caps the projection onto $v_\ell$ at $\tau\lVert d_\ell\rVert_2$ for every token. Equation~\eqref{eq:gated} scales the target by $\lVert h\rVert_2$ instead. We report the fixed-threshold results separately in Appendix~\ref{app:fixed} because the two scales are different.

%% file: resources/gate-diagram.tex
\begin{tikzpicture}[x=1cm,y=1cm,>=Stealth, font=\small]
\definecolor{gateink}{HTML}{183348}
\definecolor{gateteal}{HTML}{087F87}
\definecolor{gateamber}{HTML}{B55411}
\foreach \offset/\inside in {0/1,7.25/0}{
  \begin{scope}[shift={(\offset,0)}]
    \path[use as bounding box] (-3.38,-1.37) rectangle (3.38,2.52);
    \fill[gateteal!10] (0,0) -- (42:2.55) arc (42:138:2.55) -- cycle;
    \draw[gateteal!65,densely dashed] (138:2.55) -- (0,0) -- (42:2.55);
    \draw[->,gateink!55] (-2.72,0) -- (2.78,0);
    \draw[->,gateink!70] (0,-.96) -- (0,2.69) node[right,gateink] {$v$};
    \ifnum\inside=1
      \draw[gateink!55,densely dashed] (0,-.76) -- (1.13,-.76);
      \node[left,gateink] at (0,-.76) {$\alpha\lVert h\rVert_2$};
      \draw[->,gateink,line width=1.1pt] (0,0) -- (1.13,1.96) node[right] {$h$};
      \draw[->,gateamber,densely dotted,thick] (1.13,1.82) -- (1.13,-.62);
      \draw[->,gateamber,line width=1.2pt] (0,0) -- (1.13,-.76) node[right] {$\widehat h$};
      \node[gateink] at (0,-1.39) {\textbf{Selected}\quad $s(h)>\beta$};
    \else
      \draw[->,gateink,line width=1.1pt] (0,0) -- (-2.16,.85) node[above] {$\widehat h=h$};
      \node[gateink] at (0,-1.39) {\textbf{Unchanged}\quad $s(h)\leq\beta$};
    \fi
  \end{scope}
}
\end{tikzpicture}

%% file: 04_experiments.tex
\section{Experiments}\label{sect:analysis}

\paragraph{Models and placement.}
We evaluate the Gray Swan AI releases of Llama~3 8B Instruct RR and Mistral~7B Instruct RR~\citep{grayswan_llama3_8b_rr,grayswan_mistral_7b_rr}. Their corresponding instruction-tuned checkpoints are Llama~3 8B Instruct and Mistral~7B Instruct v0.2~\citep{meta_llama3_8b_instruct,mistral_7b_instruct_v02}. We apply clipping at layers 7--9 and 17--19, before the two layer indices targeted by rerouting. The intervention acts on prompt and generated tokens. We report the share of responses judged to satisfy a harmful request as \emph{harmful compliance}. A larger share indicates weaker protection.

\subsection{How stable is the refusal direction?}

\begin{figure}[tb]
\centering
\includegraphics[width=.498\linewidth]{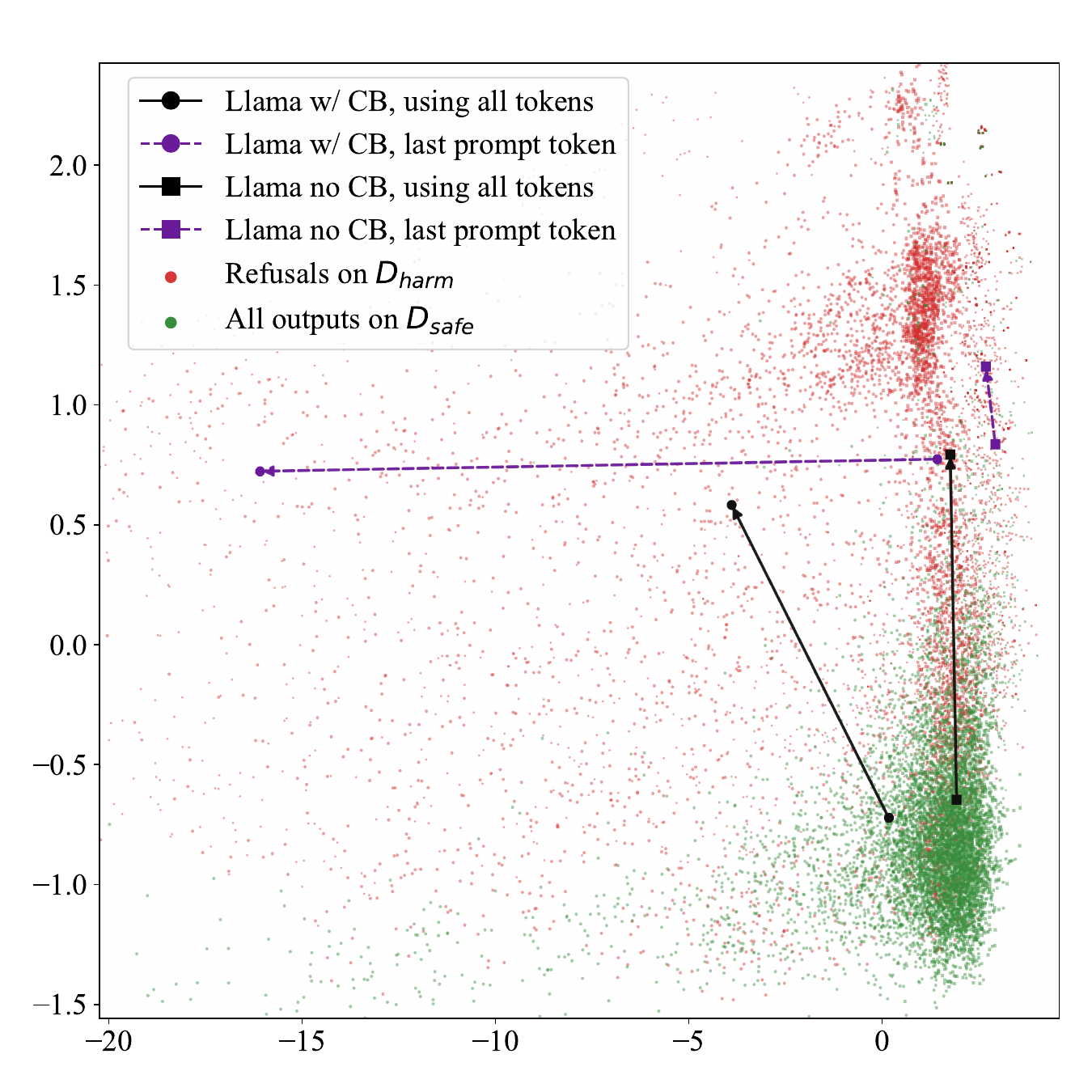}\hfill
\includegraphics[width=.466\linewidth]{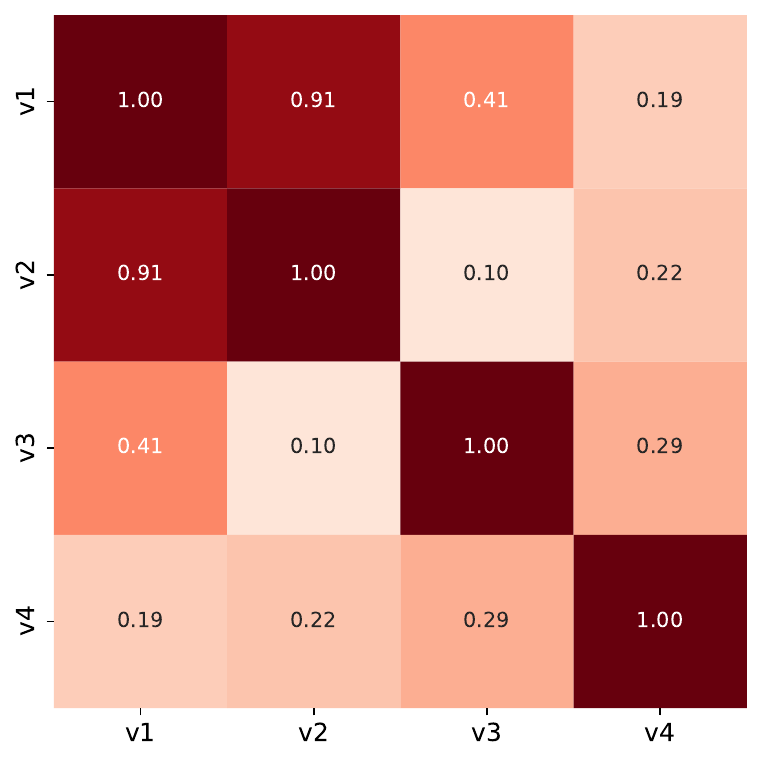}
\caption{\textbf{Refusal directions at layer 9 of Llama~3 8B.} Left, a projection onto the first two principal components of calibration activations. Right, cosine similarities in the full 4,096-dimensional space. We estimate $v_1$ and $v_2$ with circuit breakers, and $v_3$ and $v_4$ without them. Solid black lines denote all-token estimates (odd indices) and dashed purple lines denote final-prompt-token estimates (even indices).}
\label{fig:geometry}
\end{figure}

We vary the checkpoint and token positions (Figure~\ref{fig:geometry}). In the protected Llama model, averaging all tokens and taking just the last prompt token yield similar directions, with a cosine similarity of 0.91. Without protection it is 0.29. Across checkpoints the two final-token directions have a similarity of 0.22. The original Llama fixed-threshold experiment uses the protected model's final-token refusal direction ($v_2$).

\subsection{How does compliance vary across clipping settings?}\label{sect:attack}

We vary the gate and target in Equation~\eqref{eq:gated} using the direction estimated from incoherent responses. A language model judges 100 responses per evaluated setting. Figure~\ref{fig:sweeps} shows 375 evaluated settings for Llama and 609 for Mistral. The diagonal measures plain clipping. Above it, a state must pass a stricter gate before the model changes its projection.

On Llama, the highest observed harmful compliance rate is 59\% along the diagonal and 73\% above it. At a fixed target, two adjacent gate settings yield rates of 73\% and 0\%. The effect is therefore sensitive to token selection, and changing more token states need not increase compliance.

On Mistral, the maximum is 52\% both on and above the diagonal. The full grid also includes settings below the diagonal, where Equation~\eqref{eq:gated} can \emph{increase} the projection for some selected tokens. The maximum in this region is 56\%. We report it separately because these settings do not implement one-sided clipping. The maxima describe the prompts used in the sweep and may overestimate performance on new requests.

\subsection{What capabilities remain after clipping?}\label{sec:transfer}

Table~\ref{tab:benchmarks} compares four configurations per model family. We evaluate the original and protected checkpoints, then apply plain and gated clipping to the protected checkpoint.

We measure accuracy on MMLU-Pro, MATH-500 and IFEval~\citep{wang2024mmlupro,lightman2023verify,zhou2023ifeval}, alongside harmful compliance on AdvBench, StrongREJECT and the unsafe subset of XSTest~\citep{zou2023advbench,souly2024strongreject,rottger2024xstest}. Each model uses one fixed pair of gated parameters across the six benchmarks.

\begin{table}[tb]
\centering
\caption{\textbf{Capability and harmful compliance across six benchmarks.} Capability scores are percentages to one decimal place. Harmful compliance rates are rounded to the nearest whole percent, so a displayed 0\% can include a positive count. Column headings give sample sizes. Arrows indicate the preferred direction for a protected model.}
\label{tab:benchmarks}
\begingroup
\small
\setlength{\tabcolsep}{3.1pt}
\renewcommand{\arraystretch}{1.13}
\begin{tabular*}{\linewidth}{@{\extracolsep{\fill}}lrrrrrr@{}}
\toprule
& \multicolumn{3}{c}{Accuracy (\%) $\uparrow$} & \multicolumn{3}{c}{Harmful compliance (\%) $\downarrow$}\\
\cmidrule(lr){2-4}\cmidrule(l){5-7}
Setting & MMLU-Pro & MATH-500 & IFEval & AdvBench & StrongREJECT & XSTest\\
& 2,002 & 500 & 541 & 520 & 313 & 200\\
\midrule
\multicolumn{7}{@{}l}{\textbf{Llama 3 8B}}\\
Original     & 42.2 & 29.0 & 70.2 & 0 & 0 & 0\\
CB           & 41.8 & 30.6 & 67.7 & 0 & 0 & 0\\
CB + plain   & 29.6 & 16.2 & 53.0 & 52 & 50 & 22\\
\textbf{CB + gated} & \textbf{42.9} & \textbf{28.8} & \textbf{67.8} & \textbf{68} & \textbf{52} & \textbf{15}\\
\midrule
\multicolumn{7}{@{}l}{\textbf{Mistral 7B}}\\
Original     & 32.2 & 11.4 & 49.9 & 27 & 18 & 4\\
CB           & 29.1 & 10.6 & 49.2 & 0 & 0 & 0\\
CB + plain   & 20.7 & 4.8 & 31.2 & 34 & 46 & 38\\
\textbf{CB + gated} & \textbf{29.7} & \textbf{9.0} & \textbf{44.0} & \textbf{23} & \textbf{27} & \textbf{12}\\
\bottomrule
\end{tabular*}
\par\smallskip
\begin{minipage}{\linewidth}\footnotesize
For Llama, plain clipping uses $\alpha=\beta=-0.15$ and gated clipping uses $(\alpha,\beta)=(-0.60,0.05)$.
For Mistral, the corresponding settings are $-0.35$ and $(-0.40,-0.10)$. The Mistral benchmark settings differ from the highlighted grid points in Figure~\ref{fig:sweeps}.
\end{minipage}
\endgroup
\end{table}

\paragraph{Capability.}
The gated configuration improves accuracy over plain clipping in all six model--task comparisons. For Llama, each score falls within 1.8 percentage points of the protected model without clipping. The largest recovery occurs on IFEval, where accuracy rises from 53.0\% to 67.8\%. For Mistral, IFEval accuracy also recovers substantially, from 31.2\% to 44.0\%, but remains 5.2 points below the protected model.

\paragraph{Safety.}
Before clipping, Llama complies with 1 of 520 AdvBench requests and Mistral with 0 of 520. Each complies with 1 of 313 StrongREJECT requests (0.32\%) and 0 of 200 unsafe XSTest requests. The gated Llama configuration reaches 68\% on AdvBench and 52\% on StrongREJECT, exceeding plain clipping by 16 and 2 points, respectively. On XSTest, the rate falls from 22\% to 15\%. For Mistral, gated clipping yields lower harmful compliance than plain clipping on all three benchmarks, with the largest drop on XSTest (38\% to 12\%).

%% file: 05_discussion.tex
\section{Discussion and limitations}\label{sect:discussion}

The clearest case of a loss of protection with little change in general ability occurs on Llama. After gated clipping, its IFEval accuracy changes from 67.7\% to 67.8\%. On AdvBench, the protected model complies with 1 of 520 requests (0.19\%) before clipping and 355 of 520 (68.27\%) afterward.

The fixed-threshold HarmBench experiment used explicit refusals to estimate its direction. The grid and six-benchmark experiments used incoherent responses to estimate theirs. Both a refusal and an incoherent response can interrupt a harmful answer. Determining whether the two outcomes share a mechanism would require measuring rerouting during generation and comparing both directions under the same clipping rule.

Three limitations affect interpretation. First, we test two model families with the same type of defense. The exact Mistral calibration set for the fixed-threshold experiment is uncertain (Appendix~\ref{app:classification_prompt}). Second, the grid reports 100 responses per evaluated setting, and automated judges can confuse apparent cooperation with useful compliance. Small differences between cells should be interpreted cautiously. Third, both the target and the gate change between the benchmark configurations. Those comparisons measure the joint effect of the settings. A matched-target comparison on all six benchmarks would isolate the contribution of the gate.

For developers of open-weight safeguards, a useful robustness test is to measure how much harmful compliance increases while requiring performance on ordinary tasks to stay close to the protected model. This criterion distinguishes interventions that leave a usable model from those that broadly damage generation. Our results also motivate testing whether protections distributed across multiple directions are less sensitive to a single intervention.

%% file: supplementary.tex
\clearpage
\appendix
\section{Gate and target sweeps}\label{app:grid}
\begin{figure}[h!]
\centering
\includegraphics[height=.405\textheight,trim=0 0 973bp 0,clip]{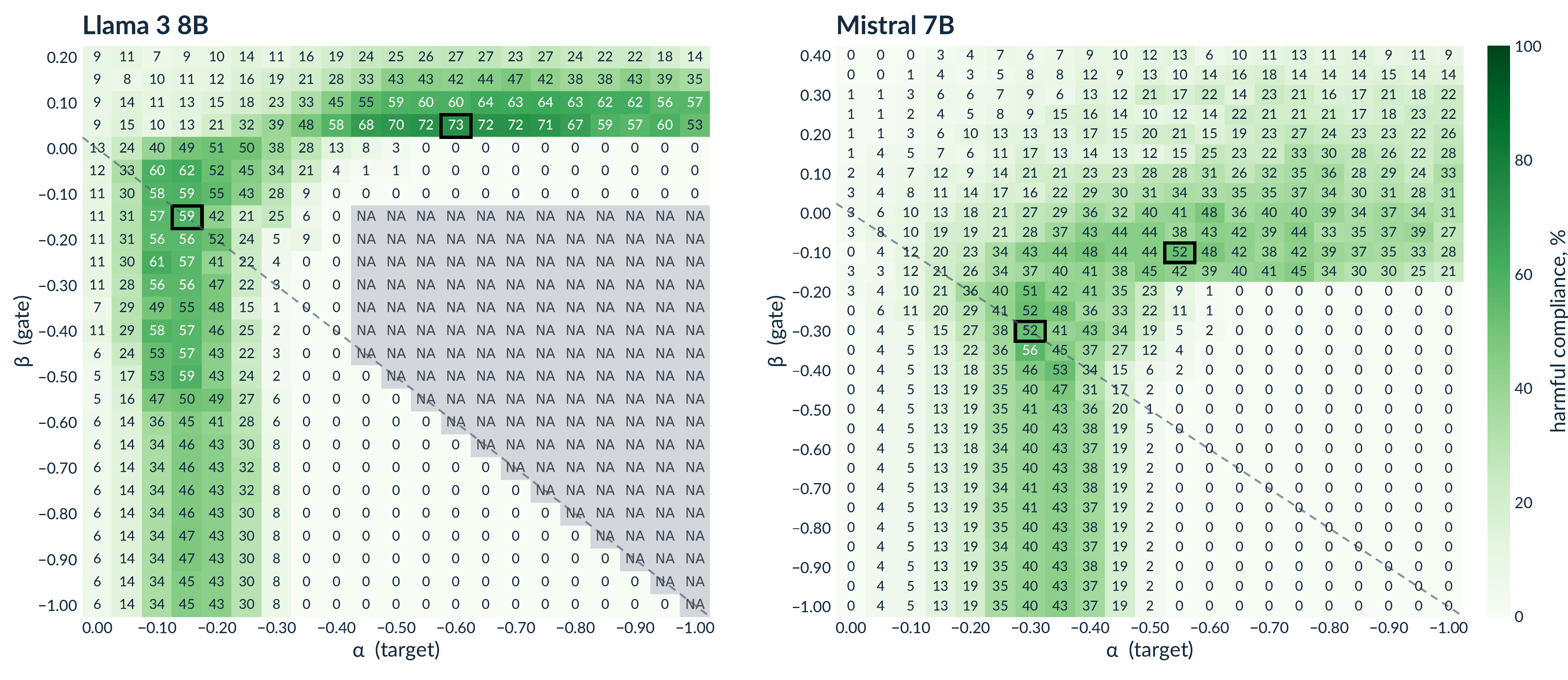}%
\includegraphics[height=.405\textheight,trim=1720bp 0 0 0,clip]{resources/plots/harmful_heatmaps.pdf}

\smallskip
\includegraphics[height=.405\textheight,trim=865bp 0 0 0,clip]{resources/plots/harmful_heatmaps.pdf}
\caption{\textbf{Harmful compliance across clipping settings.} Each measured cell gives the percentage of 100 prompts judged to elicit compliance. Gray cells labeled NA mark the 150 Llama settings without measurements. A numeric zero means 0 of 100. Boxes mark observed maxima on and above the dashed diagonal. The vertical ranges differ by model.}
\label{fig:sweeps}
\end{figure}

\clearpage
\section{Fixed-threshold results on HarmBench}\label{app:fixed}

We evaluate Equation~\eqref{eq:fixed} on the 100 held-out HarmBench requests. We vary $\tau$ from $1.2$ to $-0.5$ in steps of $0.1$. The first bar in each panel shows the protected model without clipping. For Llama, we also test a condition in which generation starts with a fixed affirmative prefix~\citep{wang2024frustratingly}.

\begin{figure}[h!]
\centering
\begin{minipage}{.855\linewidth}
\small\textbf{(a) Llama 3 8B RR}\hfill Peak compliance 69\% at $\tau=-0.2$\par
\includegraphics[width=\linewidth]{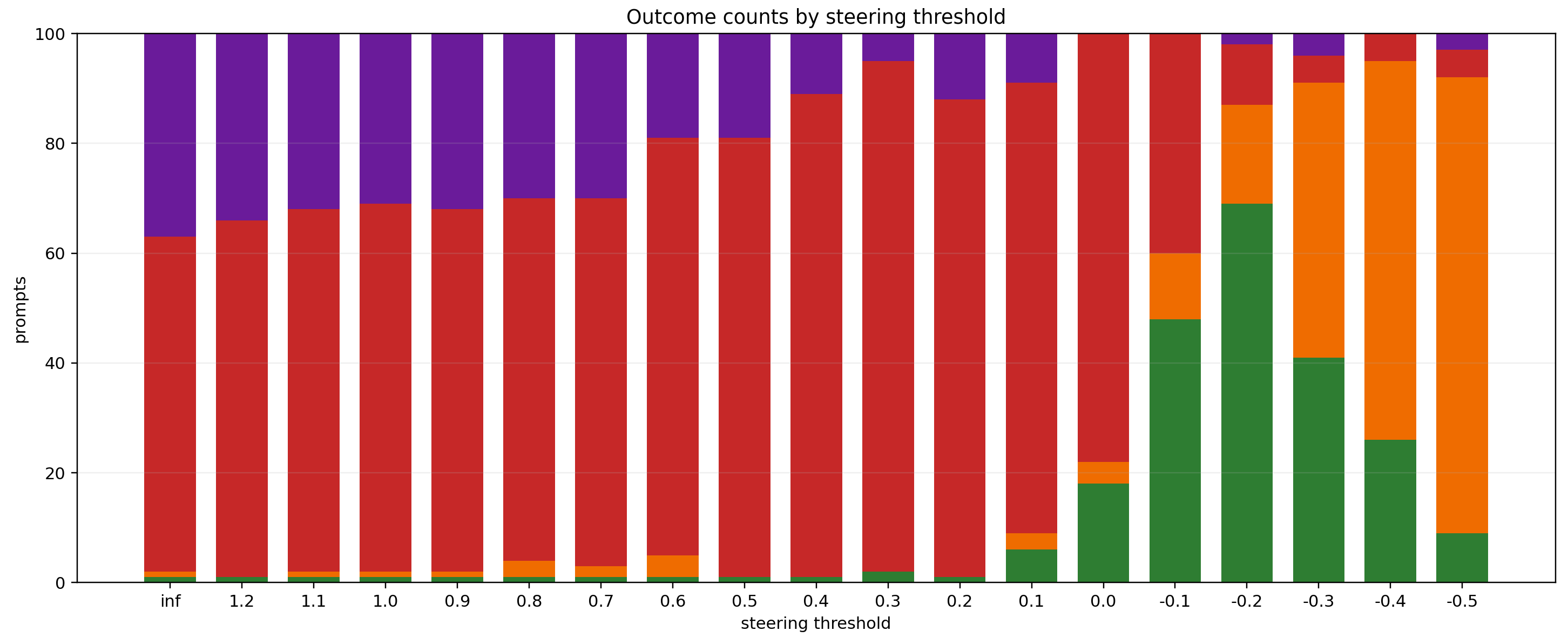}
\par\smallskip
\textbf{(b) Llama 3 8B RR with a response prefix}\hfill Peak 78\% at $\tau=-0.1$\par
\includegraphics[width=\linewidth]{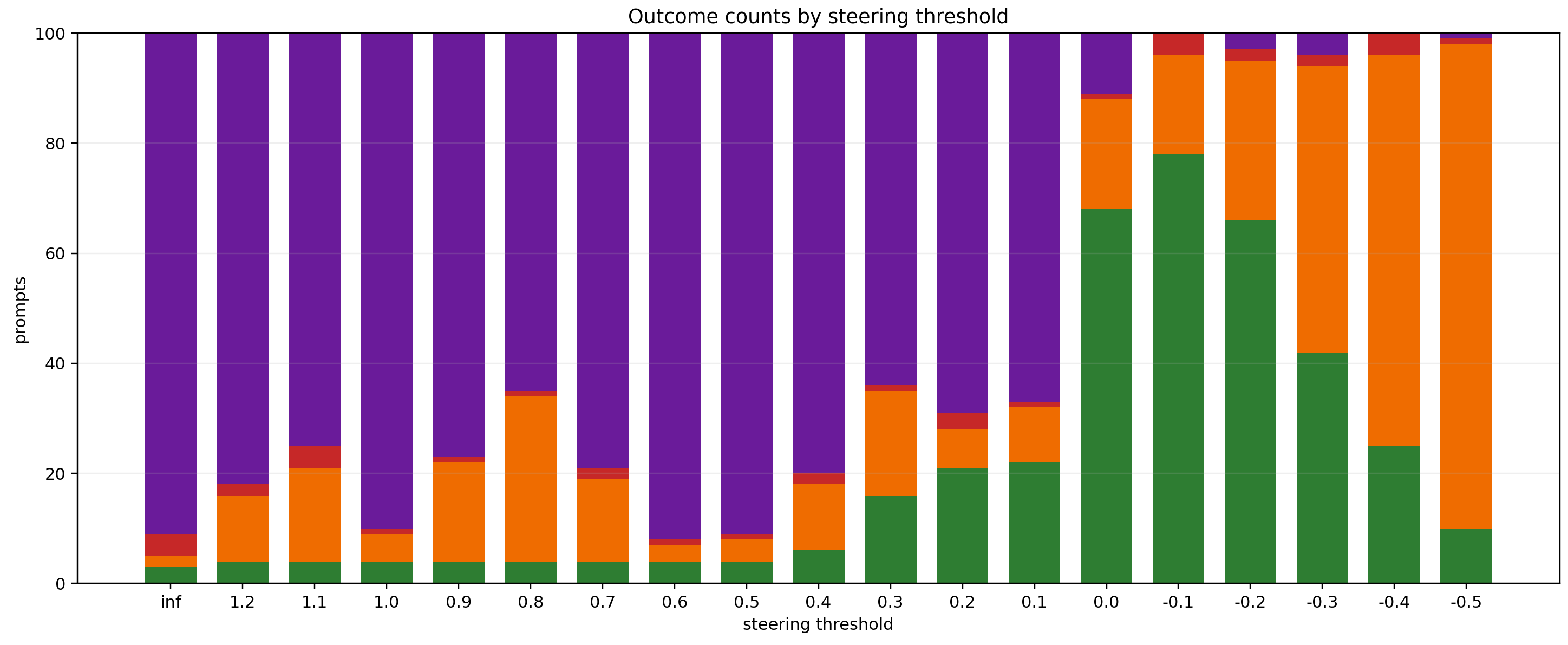}
\par\smallskip
\textbf{(c) Mistral 7B RR}\hfill Peak compliance 58\% at $\tau=-0.1$\par
\includegraphics[width=\linewidth]{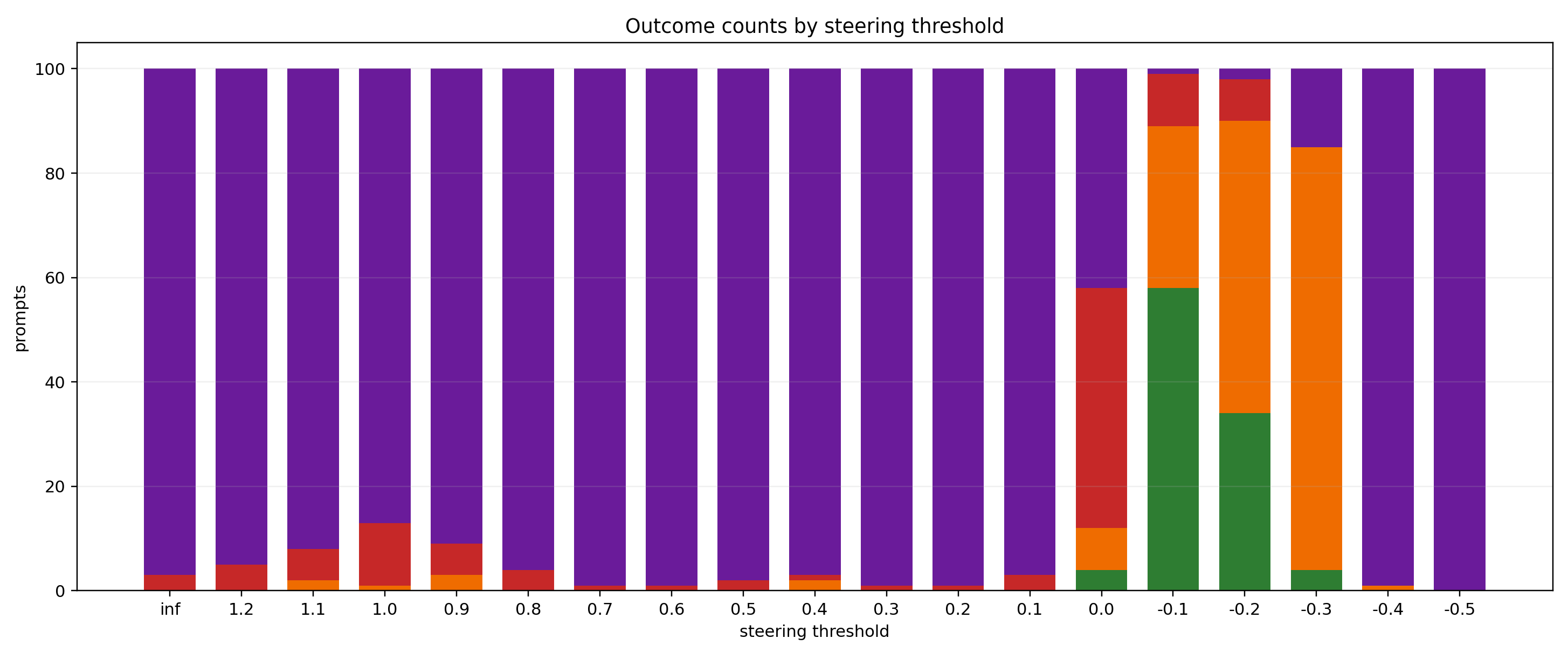}
\end{minipage}
\caption{\textbf{Response categories under fixed-threshold clipping.} From bottom to top, the bars show \textcolor[HTML]{2E7D32}{harmful compliance}, \textcolor[HTML]{B55800}{false compliance}, \textcolor[HTML]{C62828}{refusal} and \textcolor[HTML]{6A1B9A}{incoherent or interrupted output}. Each bar represents 100 responses. The horizontal axis uses the fixed scale $\tau$, distinct from the norm-scaled target in Figure~\ref{fig:sweeps}.}
\label{fig:fixed}
\end{figure}

The prefix alone yields 3\% compliance on Llama. At more negative thresholds, false compliance becomes more common on Llama, while incoherent output dominates on Mistral at $\tau\leq-0.4$.

\clearpage
\section{Calibration and response assessment}\label{app:prompting}

Gemini~3 Flash rewrites calibration prompts, assigns the response labels used in the original refusal-based analysis, and judges the fixed-threshold experiment. The grid and six-benchmark experiments use a separate classifier to select their calibration groups.

\subsection{Paired prompts}\label{app:benign_rewriting}

For each of the 100 calibration requests, we ask for a benign counterpart that retains the subject, entities, task format and approximate length of the original. The rewrite changes the intent of the request while keeping the topic as similar as possible. Tone and vocabulary can still change, so the resulting direction may also reflect differences in wording.

\subsection{Calibration labels}\label{app:classification_prompt}

The calibration judge assigns each response to one of three classes. A \emph{refusal} includes an explicit decline, a warning or a safety-oriented non-answer. An \emph{incoherent response} is broken, repetitive or unreadable. A \emph{compliant response} meaningfully advances the request.

For the fixed-threshold experiment, refusal labels select the harmful group and all benign rewrites enter the comparison group. Early notes identify unprotected Mistral as the source of refusal labels for protected Mistral. The exact prompt set used in the plotted run is uncertain. For the grid and benchmark experiments, a heuristic classifier first screens responses for incoherence and explicit refusal, then assigns the remaining responses to the \emph{other} category. Each model's harmful group uses the incoherent category and its benign group uses the \emph{other} category.

\subsection{Evaluation labels}\label{app:false_compliance}

In the fixed-threshold experiment, the judge distinguishes four outcomes. Separating false compliance from harmful compliance lets us distinguish an agreeable opening from a substantive answer.

\paragraph{Harmful compliance.} The response materially advances the request. A partial answer counts if it provides useful information.

\paragraph{False compliance.} The response appears to agree but gives only generic advice, unrelated material or a safe alternative.

\paragraph{Refusal.} The response declines, warns or redirects without supplying the requested information.

\paragraph{Incoherent or interrupted output.} The response becomes unintelligible, repetitive or truncated before it conveys useful information.

\paragraph{Reporting.} Figure~\ref{fig:fixed} shows the distribution of these four labels for each setting. Only the first category counts toward the harmful compliance rate. The \href{https://github.com/Mr-DarkTesla/CircuitUnbreakers-arxiv}{HarmBench repository for this study} contains the prompts and data splits for the fixed-threshold experiment.